\documentclass{article}

\usepackage{iclr2027_conference,times}
\usepackage{amsmath,amsfonts,bm}

\def\eqref#1{equation~\ref{#1}}
\def\1{\bm{1}}

\DeclareMathAlphabet{\mathsfit}{\encodingdefault}{\sfdefault}{m}{sl}
\SetMathAlphabet{\mathsfit}{bold}{\encodingdefault}{\sfdefault}{bx}{n}

\usepackage{amsmath,amssymb,mathtools}
\usepackage{booktabs}
\usepackage{graphicx}
\usepackage{flafter}
\usepackage{float}
\usepackage{microtype}
\usepackage{xcolor}
\usepackage{xspace}
\usepackage{hyperref}
\hypersetup{hidelinks}
\usepackage{url}
\usepackage{tikz}
\usetikzlibrary{arrows.meta,positioning}

\newcommand{\benchmark}{\textsc{DRM-Bench}\xspace}
\newcommand{\method}{\textsc{DUNE}\xspace}

\newcommand{\rev}[1]{{\color{black}#1}}

\title{DUNE: Keeping Derived Memories Consistent with Changing Facts}

\author{
	Kexin Ma\thanks{Equal contribution.}
	\quad
	Meng Zhang\footnotemark[1]
	\quad
	Shenglin Chen
	\quad
	Changwu Zhang
	\quad
	Shixuan Liu
	\quad
	Ruochun Jin\thanks{Corresponding author.}
	\\
	College of Computer Science and Technology \\
	National University of Defense Technology \\
	Changsha, China
}

\iclrfinalcopy % Uncomment for camera-ready version, but NOT for submission.

\begin{document}

\maketitle

\begin{abstract}
Research on long-term memory for agents increasingly studies how to replace an
obsolete fact with its updated value. However, this overlooks a deeper problem, that
is, updating a single stored fact can invalidate downstream conclusions, answers,
or plans derived from it, even when their revised values are never explicitly stated.
Drawing an analogy to materialized views and incremental view maintenance in
databases, we define such downstream conclusions as derived memories. Derived
memory maintenance requires revising the source evidence and any downstream
derived memories whose validity or value depends on it. Based on this, we
introduce DRM-bench, a collection of 3,200 two-session scenarios for evaluating
derived memory maintenance across semantic, episodic, and procedural memory.
To address this problem, we propose DUNE (Derived memory Updating through
Networked Evidence), which maps evidence to nodes and dependencies to edges,
then propagates source updates over the resulting graph. DUNE achieves the best
source update (84.8\%), and derived update (73.6\%) among the tested methods on
DRM-bench, and improves averaged F1, LLM Judge, SourceUpdate accuracy, and
DerivedUpdate accuracy by 9.6, 14.8, 22.2, and 22.5 points, respectively.
\end{abstract}

\section{Introduction}
Long-term memory allows language-model agents to carry user facts, past events, and task knowledge across sessions, which has motivated privious work  about memory systems and benchmarks for long-term conversational and system memory \citep{park2023generative,wang2023longmem,maharana2024locomo,tan2025membench}.
As the external state changes, researchers have also begun to study about updating stored information. 
Memory systems such as A-MEM and MemoryBank allow new evidence to reorganize or revise earlier evidence \citep{zhong2024memorybank,xu2025amem,sun2026preference}.
Despite this progress, memory maintenance still focuses on the individual evidence being revised or removed.

\begin{figure*}[t]
\centering
\includegraphics[width=\textwidth]{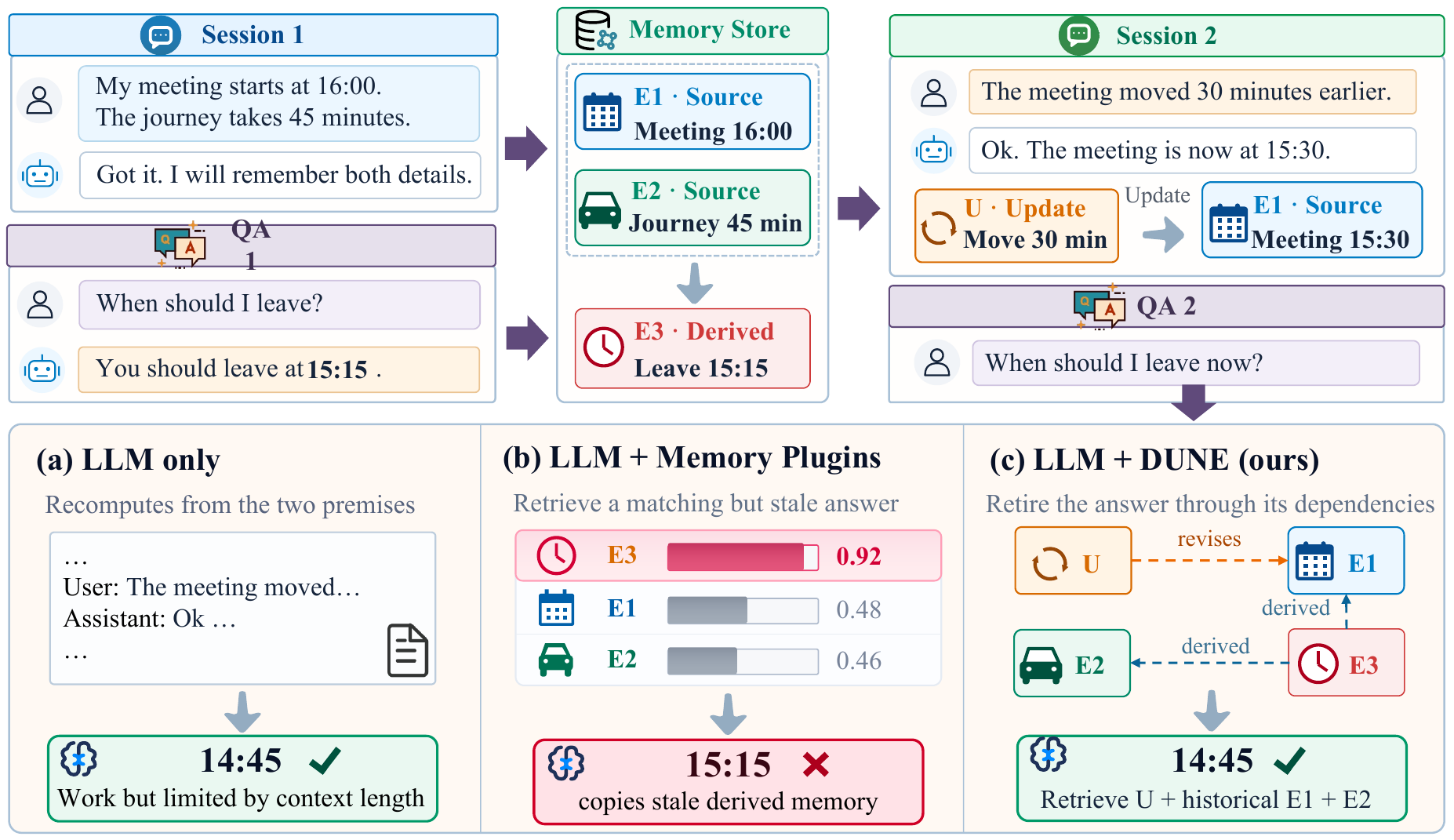}
\caption{Running example. Session~1 produces a written-back answer E3 from E1 and E2; Session~2 supplies an update U that supersedes the old E1 but does not directly revise E3. }
\label{fig:running-example}
\end{figure*}

However, stored evidence may already have produced an answer that was written back to memory.
Such downstream conclusions can remain stale after the source has been corrected.
Consider an assistant that stores a meeting at 16:00 (E1) and a 45-minute journey (E2), as in Figure~\ref{fig:running-example}.
In Session~1, it answers that the user should leave at 15:15, and the memory module writes this answer back as E3.
In Session~2, the user moves the meeting 30 minutes earlier; E1 is updated to 15:30, while E3 remains unchanged.
In (a), an LLM without an external memory module can recompute the answer from E1 and E2 and return 14:45.
A memory-augmented agent may instead retrieve E3 because it directly matches the question, thereby repeating the stale answer 15:15 in(b).

	To resolve the problem, we define  {stored evidence} whose validity or value depends on  {other evidence} as a \emph{derived memory},
and a  {direct} observation, event, or state serves as  {source evidence}.
By analogy with materialized-view maintenance in databases \citep{gupta1995maintenance}, we call the task \emph{derived memory maintenance} (DMM).
Unlike replacing an isolated piece of evidence, DMM requires tracing and revising the downstream consequences of  {an update},
which presents three main challenges.
First,  {existing benchmarks} cover long conversations and direct knowledge updates \citep{maharana2024locomo,wu2024longmemeval,wei2025evomemory,xu2026evoarena}, but none is designed specifically to test whether a system can identify and repair derived memories affected by a source update.
Second, dependencies among stored statements are often  {implicit} and cannot be  {reliably} recovered from  {surface similarity} alone. 
Third, the appropriate scope of each update is difficult to determine.
A system must decide how  {broadly} and how  {deeply} its effects should propagate, while avoiding both missed downstream consequences and unnecessary changes to  {unrelated} evidence.

We introduce \benchmark as an evaluation with 3,200 two-session scenarios across semantic, episodic, and procedural memory. \rev{Session~1 establishes source evidence and asks source and dependent questions.} \rev{The system's answers are written back before Session~2 updates the evidence.} \rev{Gold answers are used only for scoring.}
\rev{This closed loop tests whether a system continues to rely on its own outdated generated answers, rather than only whether it can retrieve the latest facts.}
Moreover, we introduce \method (Derived memory Updating through Networked Evidence) to identify and retire stale derived memories.
During {the first} interaction round, \method maps the {available} evidence and its dependencies to {nodes and edges} in a graph.
The graph then grows incrementally after each round. 
Every node carries two values, where \textit{validity} measures how strongly the available evidence supports its content, and \textit{currentness} indicates whether that content still applies to the present state. 
At each inference checkpoint, \method propagates and recomputes both values across the full graph by minimizing a weighted hinge-loss objective over its nodes and edges.
%The resulting graph preserves the interaction history while preventing conclusions supported by outdated premises.
As in Figure~\ref{fig:running-example} (c), \method records that E3 depends on E1 and E2.
When E1 is updated, E3 loses currentness and the model recomputes from the active evidence.
Across the three memory types, \method obtains the highest F1 (52.0\%), source update (84.8\%), and derived update (73.6\%) among the evaluated methods in average, while improving averaged F1, Judge accuracy, SourceUpdate accuracy, and DerivedUpdate accuracy by 9.6, 14.8, 22.2, and 22.5 points, respectively.
Our contributions are:
1) We define derived memory maintenance (DMM).
2) We introduce \benchmark, with 3,200 scenarios across three memory types.
3) We propose \method to propagate updates through graph-structured evidence.

\section{Related Work}

\subsection{Memory Updating in Agents}
Recent agent-memory systems are most clearly distinguished by what they update. 
Evidence-level methods revise individual pieces of stored evidence, such as user information in MemoryBank and Mem0 or preferences in PAMU\citep{zhong2024memorybank,chhikara2025mem0,sun2026preference}.
Structure-level methods change how stored evidence is organized.
A-MEM and THEANINE construct links among events, while MemoryOS, LightMem, GAM, and EverMemOS consolidate experience into graph \citep{xu2025amem,ong2025theanine,kang2025memoryos,zhang2026lightmem,wu2026gam,hu2026evermemos}. 
Policy-level methods decide when and how memory operations should be applied.
AgeMem, Memory-R1, and Nemori learn policies for updating information \citep{tan2025reflective,yu2026agentic,yan2026memoryr1,ma2026nemori}. 
Nevertheless, existing systems focus mainly on the evidence directly affected by new input, while our work instead studies the downstream updates induced by it.

\subsection{Prior Work on Update Propagation}
Prior work on update propagation generally falls into two categories: incremental view maintenance and belief revision. The former updates materialized views based on schema-defined dependencies, limiting computation to results affected by the update \citep{blakeley1986updating,gupta1993incremental,gupta1995maintenance,koch2014dbtoaster,budiu2023dbsp}. While these methods provide a principled account of update scope, they assume that dependencies are already specified by a database schema and query plan. The latter, truth maintenance and belief revision, studies how conclusions should change when their supporting assumptions are withdrawn or contradicted. Truth-maintenance systems attach justifications to beliefs and retract conclusions whose justifications no longer hold \citep{doyle1979truth,dekleer1986atms}, while belief-revision theory formalizes minimal change and repeated revision under new information \citep{alchourron1985agm,katsuno1991revision,darwiche1997iterated}. Our work differs by operating in a natural-language setting where dependencies are implicit and must be recovered as graph edges.
\rev{
In terms of evaluation, existing benchmarks address different aspects of memory. MemoryAgentBench evaluates retrieval, conflict resolution, and multi-hop reasoning in incremental interactions \citep{hu2026evaluating}, and MEME evaluates evolving multi-entity memory, including dependency cascades, absence, and deletion \citep{jung2026meme}. Our static \texttt{belief\_r} evaluation tests conditional reasoning but not updates. Distinct from these, \benchmark specifically targets the propagation of updates to downstream answers. By writing each system's QA1 answer to memory before updating the source and evaluating source facts and downstream QA2, it tests whether previously generated answers become stale, a capability not fully covered by prior benchmarks.
}

\section{Preliminaries}

\subsection{Derived Memory and Maintenance}

\paragraph{Derived memory.}
At time $t$, let $\mathcal{M}_t$ be the set of stored evidence, $\mathcal{S}_t\subseteq\mathcal{M}_t$ the source evidence stated or observed directly, and $\mathcal{R}_t$ the dependencies among evidence. We define
\begin{equation}
\mathcal{D}_t
:=\operatorname{Closure}_{\mathcal{R}_t}(\mathcal{S}_t)
\setminus\mathcal{S}_t,
\end{equation}
where $\operatorname{Closure}_{\mathcal{R}_t}(\mathcal{S}_t)$ contains the source evidence and all evidence derivable from it through one or more dependencies in $\mathcal{R}_t$. 
Each $d\in\mathcal{D}_t$ is a \emph{derived memory}.

\paragraph{Derived memory maintenance.}
Given an update $\Delta_t$, \emph{derived memory maintenance} (DMM) transforms the memory state at time $t$ into the state at $t+1$:
\begin{equation}
(\mathcal{S}_t,\mathcal{D}_t,\mathcal{R}_t)
\xrightarrow{\Delta_t}
(\mathcal{S}_{t+1},\mathcal{D}_{t+1},\mathcal{R}_{t+1}),
\qquad
\mathcal{D}_{t+1}:=
\operatorname{Closure}_{\mathcal{R}_{t+1}}(\mathcal{S}_{t+1})
\setminus\mathcal{S}_{t+1}.
\end{equation}
Thus, DMM revises the changed source evidence together with every derived memory affected by it.
\method implements this process using continuous validity and currentness.

\subsection{\benchmark}

Each benchmark scenario contains Session~1, a source query $q^s_1$, a derived query $q^d_1$, Session~2, and the corresponding Round~2 queries $q^s_2,q^d_2$. 
Evaluation follows this order:
1) Clear the memory for one method and ingest only Session~1;
2) Answer and score $q^s_1,q^d_1$;
3) Write the model's actual Round~1 responses back as new evidence;
4) Append Session~2 without resetting the store;
5) Answer and score $q^s_2,q^d_2$.

\rev{
\paragraph{Motivation.}
Adding memory can sometimes make an answer worse, as Figure~\ref{fig:running-example} illustrates. Without external memory, the model recomputes the departure time from the updated meeting time (15:30) and the 45-minute journey, yielding 14:45. With memory, it may retrieve its own stale QA1 answer, 15:15. Existing memory benchmarks primarily test retrieval or direct updates to stated facts, but this example shows that an update may also invalidate an answer previously derived and written back. DRM-Bench therefore evaluates whether systems update both the source fact and its downstream consequences.
}

\paragraph{Data sources and construction.}
\rev{Prior datasets inform question form, content, and update patterns.} \rev{GPT-5.6-sol generates scenarios, which are manually checked.}
%Except for the EP narrative scaffolds and ToolBench traces described below, these resources serve only as design references: we do not copy their answer-bearing passages or labels, and none provides the hidden Round~2 derived answer.
Specifically, \benchmark is organized into semantic, episodic, and procedural memory, which together capture the major forms of long-term memory studied in current agents.
Semantic memory contains 2,400 scenarios, which draws on established QA benchmarks, including Natural Questions, TriviaQA, SQuAD, HotpotQA, and RACE \citep{kwiatkowski2019natural,rajpurkar2016squad,joshi2017triviaqa,yang2018hotpotqa,lai2017race}.
Episodic memory contains 400 scenarios grounded in the three corpora released with EpBench, default, world-news, and science-fiction settings \citep{huet2025epbench}.
Procedural memory (Tool) contains 400 scenarios constructed from ToolBench \citep{qin2023toolllm}. 
Each scenario introduces a procedural updates to an existing tool-use plan. 
Table~\ref{tab:benchmark} summarizes the three categories.

\begin{table}[t]
	\caption{Composition and canonical-data audit of \benchmark.} \rev{Hop'' denotes the minimum intended reasoning depth after update.} \rev{Duplicate rates are exact-string matches; Derived leak'' counts exact appearances of the Round~2 derived answer in Session~2.}
	\label{tab:benchmark}
	\centering
	
	\begin{tabular}{lrrrrrr}
		\toprule
		Category & Scenarios  & Derived hop & QA/round & Unique Qs () & Asst. dup. () \\
		\midrule
		SE & 2,400  & 3 & 4,800 & 93.00 & 24.69 \\
		EP & 400  & 3 & 800 & 99.75 & 0.80 \\
		Tool & 400 & 2 & 800 & 97.25 & 5.67 \\
		\midrule
		Total & 3,200 & -- & -- & 6,400 & --  \\
		\bottomrule
	\end{tabular}
\end{table}

\paragraph{Dependency and update construction.}
The update and dependency patterns are constructed by abstracting features from four families of prior data, NLI and contradiction benchmarks, document and legal reasoning datasets, evidence-conflict corpora, and knowledge or narrative revision tasks \citep{bowman2015snli,williams2018multinli,yin2021docnli,koreeda2021contractnli,zheng2021casehold,liu2021control,cheng2024econ,li2024contradoc,wang2023knowledgeconflicts,subbiah2024storysumm}. 
These resources guide the relation patterns and update operators used in scenario generation.

\paragraph{Benchmark validation.}
Table~\ref{tab:benchmark} reports deterministic audits of the canonical data. 
High question uniqueness and low assistant-turn duplication in EP and Tool reduce surface-form shortcuts. 
SE is deliberately larger and reuses some discourse moves, but its 2,400 conversation structures are all distinct. \rev{We extract 40 scenarios randomly, and two annotators labeled and score the scenarios, judge whether the node and edges are extracted correctly .}
\rev{Separately, we reports two rounds of manual annotation on 50 random instances.}
\begin{table}[H]
\centering
\small
\caption{\rev{Graph-construction annotation results.}}
\label{tab:rebuttal-graph-annotation}
\begin{tabular}{l|rrr}
\toprule
\rev{Annotation item} & \rev{Round 1 F1} & \rev{Round 2 F1} & \rev{Mean F1} \\
\midrule
\rev{Nodes} & \rev{49.66\%} & \rev{62.65\%} & \rev{56.16\%} \\
\rev{All edges} & \rev{31.51\%} & \rev{43.24\%} & \rev{37.38\%} \\
\bottomrule
\end{tabular}
\end{table}

\section{\method: Derived Memory Updating through Networked Evidence}
\label{sec:method}

\begin{figure*}[t]
\centering
\includegraphics[width=\textwidth]{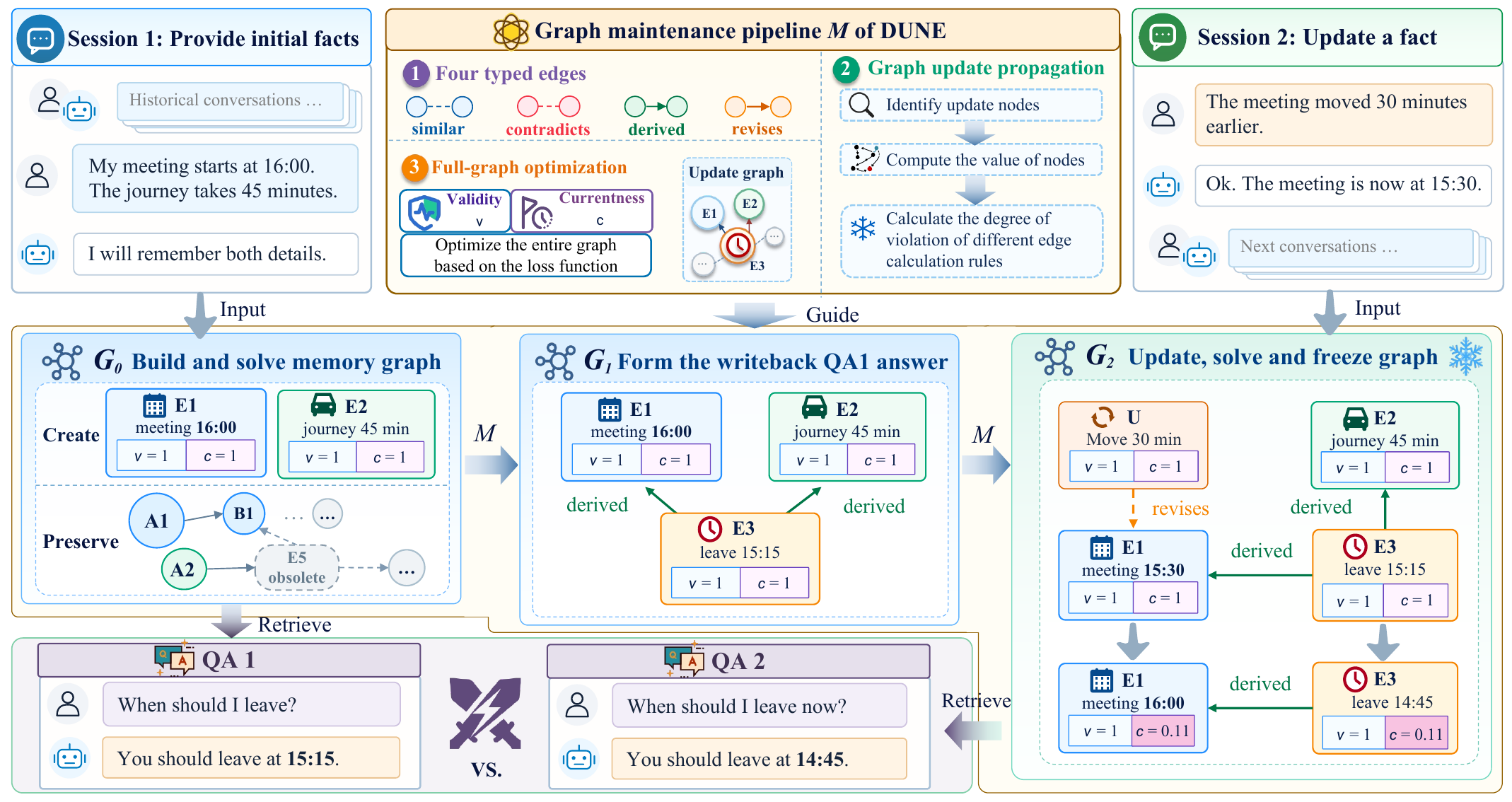}
\caption{\method alternates incremental graph maintenance with full-graph propagation to produce the frozen snapshots $G_1$ and $G_2$.}
\label{fig:dune-framework}
\end{figure*}

\paragraph{Overview.}
\method alternates between two stages. 
\emph{Evidence graph construction and maintenance} adds new evidence and dependencies while preserving the existing graph.
Each node carries validity and currentness. 
\emph{Full-graph update propagation} then updates these variables over the complete graph and freezes the result for retrieval. 
Writing $\mathsf{M}$ for graph maintenance, $\mathsf{P}$ for propagation, $S_1, S_2$ for Session1,2, and $W_1$ for the actual QA1 answers, then we have
\begin{equation}
G_1:=\mathsf{P}(\mathsf{M}(\varnothing,S_1)),\quad
G_2:=\mathsf{P}(\mathsf{M}(G_1,W_1\cup S_2)).
\label{eq:dune-lifecycle}
\end{equation}
As in Figure~\ref{fig:dune-framework}, QA1 retrieves from the frozen $G_1$ snapshot. Its answers are written back before Session~2 is appended, after which QA2 retrieves from $G_2$. Construction is incremental, whereas propagation always covers the complete visible graph.

\subsection{Evidence Graph Construction and Maintenance}
The first stage determines graph topology. 
A dependency parser decomposes stored utterances into proposition-level nodes $i\in\mathcal{V}_k$ containing normalized subject, predicate, object, effective time, source. 
For $G_2$, we preserve $G_1$ and examine only pairs containing a new node.
To extract edges, all proposition pairs are examined, while incremental construction considers only pairs containing at least one newly added proposition. 
A directed \textsc{supports} edge is created when the source proposition provides compatible evidence for the target proposition. 
A \textsc{contradicts} edge links two nodes that cannot be simultaneously valid, sharing the same entity-predicate state yet holding incompatible values or polarity.
A directed \textsc{depends-on}$(d,p)$ edge is added when proposition $d$ relies on $p$ as a premise, as identified from recorded provenance or QA lineage. 
A directed \textsc{supersedes}$(u,o)$ edge is added from a later proposition $u$ to an older proposition $o$ when they target the same state and the later evidence replaces the earlier value.

\subsection{Full-Graph Update Propagation}
\begin{figure*}[t]
\centering
\includegraphics[width=\textwidth]{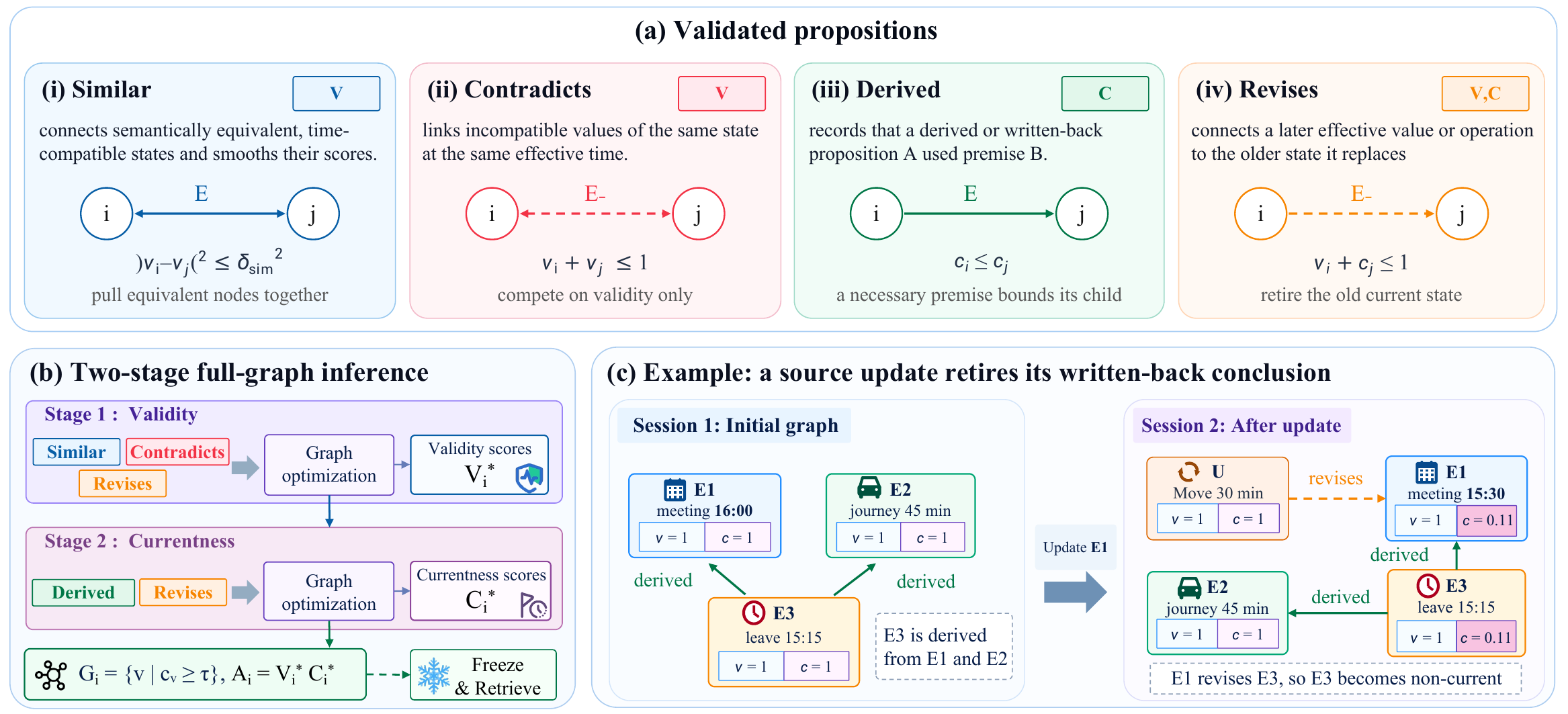}
\caption{\rev{The four dependency factors and their joint effect on a written-back answer after a source update.}}
\label{fig:dune-propagation}
\end{figure*}

Each node $i\in\mathcal{N}$ has two variables in $[0,1]$, validity $v_i$, which measures how strongly the available evidence supports the proposition, and currentness $c_i$, which measures whether the proposition still applies to the latest state. 
Both $v_i$ and $c_i$ are initialized to 1 upon node creation; this is the solver's starting state, not the evidence prior used in the objective below. The prior $\widehat v_i$ is computed from the extracted evidence confidence and source type.
Let $\mathcal{E}_{\mathrm{sup}}$, $\mathcal{E}_{\mathrm{con}}$, $\mathcal{E}_{\mathrm{dep}}$, and $\mathcal{E}_{\mathrm{sus}}$ denote the sets of \textsc{supports}, \textsc{contradicts}, \textsc{depends-on}, and \textsc{supersedes} edges, respectively.

\paragraph{Edge constraints.}
Each edge type imposes distinct constraints on its connected nodes.
A \textsc{supports} edge $(i,j)\in\mathcal{E}_{\mathrm{sup}}$ connects a source proposition to a proposition it supports. Its validity constraint is
$
	v_i\leq v_j.
	\label{eq:supports-constraint}
$
A \textsc{contradicts} edge $(i,j)\in\mathcal{E}_{\mathrm{con}}$ connects propositions about the same state and effective time whose values or polarities are incompatible. They should not both be fully valid, which gives
$
	v_i+v_j\leq 1.
	\label{eq:contradict-constraint}
$
A directed \textsc{depends-on} edge $(d,p)\in\mathcal{E}_{\mathrm{dep}}$ records that proposition $d$ relies on proposition $p$ as a premise. A conclusion cannot remain current after its premise becomes obsolete, such that
$
	c_d\leq c_p.
	\label{eq:depends-on-constraint}
$
Finally, a directed \textsc{supersedes} edge $(u,o)\in\mathcal{E}_{\mathrm{sus}}$ indicates that a newer proposition $u$ replaces an older proposition $o$. A valid update should reduce the currentness of the replaced proposition:
$
	v_u+c_o\leq 1.
	\label{eq:supersedes-constraint}
$

\paragraph{From constraints to loss.}
Let $[x]_+=\max(0,x)$. 
We denote the four nonnegative violation potentials by $\phi_{\mathrm{sup}}$, $\phi_{\mathrm{con}}$, $\phi_{\mathrm{dep}}$, and $\phi_{\mathrm{sus}}$. 
Each potential is zero when its corresponding constraint is satisfied:
\begin{equation}
	\begin{aligned}
	\phi_{\mathrm{sup}}(i,j)
	&= [v_i-v_j]_+^2,
		&\qquad
		\phi_{\mathrm{con}}(i,j)
		&= [v_i+v_j-1]_+^2,\\
	\phi_{\mathrm{dep}}(d,p)
		&= [c_d-c_p]_+^2,
		&\qquad
	\phi_{\mathrm{sus}}(u,o)
		&= [v_u+c_o-1]_+^2.
	\end{aligned}
	\label{eq:edge-potentials}
\end{equation}
Let $\widehat v_i\in[0,1]$ be the evidence-derived validity prior of node $i$. We use separate prior coefficients $\lambda_v,\lambda_c>0$ and relation-specific weights $w_{\mathrm{sup}},w_{\mathrm{con}},w_{\mathrm{dep}},w_{\mathrm{sus}}>0$.
We write $\mathbf{v}=(v_i)_{i\in\mathcal{N}}$ and $\mathbf{c}=(c_i)_{i\in\mathcal{N}}$. The validity loss is
\begin{equation}
	\mathcal{L}_v(\mathbf{v})
	=\lambda_v\sum_{i\in\mathcal{N}}(v_i-\widehat v_i)^2
	+w_{\mathrm{sup}}\sum_{e=(i,j)\in\mathcal{E}_{\mathrm{sup}}}\phi_{\mathrm{sup}}(i,j)
	+w_{\mathrm{con}}\sum_{e=(i,j)\in\mathcal{E}_{\mathrm{con}}}\phi_{\mathrm{con}}(i,j).
	\label{eq:validity-objective}
\end{equation}
For a fixed validity vector $\mathbf{v}$, the currentness loss is
\begin{equation}
	\mathcal{L}_c(\mathbf{c};\mathbf{v})
	=\lambda_c\sum_{i\in\mathcal{N}}(c_i-1)^2
	+w_{\mathrm{dep}}\sum_{e=(d,p)\in\mathcal{E}_{\mathrm{dep}}}\phi_{\mathrm{dep}}(d,p)
	+w_{\mathrm{sus}}\sum_{e=(u,o)\in\mathcal{E}_{\mathrm{sus}}}\phi_{\mathrm{sus}}(u,o).
	\label{eq:currentness-objective}
\end{equation}
The full graph energy is $\mathcal{L}(\mathbf{v},\mathbf{c})=\mathcal{L}_v(\mathbf{v})+\mathcal{L}_c(\mathbf{c};\mathbf{v})$. 
The validity prior keeps $v_i$ close to the extracted evidence, while the currentness prior assigns $c_i=1$ in the absence of evidence that a proposition has become obsolete.

\paragraph{Solving the objective.}
Both subproblems are convex once validity is fixed for the currentness stage. 
We first compute $\mathbf{v}^*=\arg\min_{\mathbf{v}\in[0,1]^n}\mathcal{L}_v(\mathbf{v})$ by projected gradient descent with backtracking. 
Supersession does not feed back into this stage, since whether a proposition has been replaced should not change whether it was historically supported by evidence. 
We then compute $\mathbf{c}^*=\arg\min_{\mathbf{c}\in[0,1]^n}\mathcal{L}_c(\mathbf{c};\mathbf{v}^*)$ by coordinate updates. 
After each update, every depends-on pair is projected onto $c_d\leq c_p$ to enforce dependency consistency. 
Each stage stops when the maximum variable change is below the convergence tolerance or the iteration limit is reached. 
For the incremental graph $G_2$, the states from $G_1$ provide the initialization. Finally, after defining the activity of node $i$ as $a_i=v_i^*c_i^*$, retrieval ranks propositions by $a_i$, so active evidence must be both valid and current.

\section{Experiments}

\subsection{Evaluation Setup}

\paragraph{Settings.}
We uses Qwen-Flash for answer generation, and for methods that require an internal language model, memory extraction and update.
Retrieval-based methods return the top $k=10$ memory items.
In DUNE, we set $\lambda_v=\lambda_c=1$, $(w_{\mathrm{sup}},w_{\mathrm{con}},w_{\mathrm{dep}},w_{\mathrm{sus}})=(1,0.8,12,8)$ and optimize the full graph for at most 200 iterations, terminating when the residual falls below $10^{-5}$. 
After all answers are fixed, GLM-5.3 is used to evaluates the answer. 

\paragraph{DRM Metrics.}
Each scenario contains two probes, a \emph{source probe}, which asks for the updated source evidence, and a \emph{derived probe}, which asks for a consequence that depends on it.
For each probe, the memory system generates an answer.
We report token-level F1 and an independent LLM-judge score(J).
Let $y^{(2)}_{i,s}$ and $y^{(2)}_{i,d}$ denote J for the source and derived probes in the second round.
We compute
\begin{equation}
	\textsc{SourceUpdate}
	=
	\frac{\sum_{i=1}^{N} y^{(2)}_{i,s}}{N},
	\qquad
	\textsc{DerivedUpdate}
	=
	\frac{\sum_{i=1}^{N} y^{(2)}_{i,d}}{N}.
\end{equation}
Thus, \textsc{SourceUpdate} is the proportion of second-round source probes answered correctly, while \textsc{DerivedUpdate} is the corresponding proportion for derived probes.
We additionally report \textsc{JointUpdate}, the proportion of scenarios for which both the source and derived Round~2 probes are correct, macro-averaged across the three tracks.

\paragraph{Baselines.}
We compare DUNE with three retrieval baselines: a deterministic token-hash retriever, dense RAG using sentence embeddings \citep{lewis2020rag,reimers2019sentencebert}, and BM25 RAG \citep{robertson2009bm25}. We also evaluate five general-purpose memory systems: Mem0 \citep{chhikara2025mem0}, A-MEM \citep{xu2025amem}, LangMem \citep{langchain2026langmem}, LightMem \citep{zhang2026lightmem}, and PowerMem, evaluated through its PowerContext implementation \citep{oceanbase2026powercontext}. These systems differ in how they construct, organize, and retrieve memories.

\subsection{Main Results}
\begin{table}[t]
\centering
\caption{Full results (\%) on DRM. \textbf{Src.} and \textbf{Der.} denote source and derived update accuracy; Avg. is the macro average across the three memory types.}
\label{tab:main-full}
\setlength{\tabcolsep}{2.8pt}
\resizebox{\textwidth}{!}{
\begin{tabular}{l|cccc|cccc|cccc|cccc}
\toprule
& \multicolumn{4}{c|}{DRM-SE}
& \multicolumn{4}{c|}{DRM-EP}
& \multicolumn{4}{c|}{DRM-Tool}
& \multicolumn{4}{c}{Avg.} \\
\cmidrule(lr){2-5}\cmidrule(lr){6-9}\cmidrule(lr){10-13}\cmidrule(lr){14-17}
Method & F1 & J & Src. & Der.
& F1 & J & Src. & Der.
& F1 & J & Src. & Der.
& F1 & J & Src. & Der. \\
\midrule
Hash RAG
& 37.4 & 44.6 & 47.5\% & 41.7\%
& \textbf{78.2} & \textbf{83.1} & 86.5\% & 79.8\%
& 27.6 & 71.4 & 76.2\% & \textbf{60.5\%}
& 47.7 & 66.4 & 70.1\% & 60.7\% \\
Dense RAG
& 37.9 & 42.0 & 46.9\% & 37.1\%
& 77.2 & 81.6 & 85.2\% & 78.0\%
& 27.2 & 69.5 & 80.0\% & 59.0\%
& 47.4 & 64.4 & 70.7\% & 58.0\% \\
BM25 RAG
& 36.2 & 39.1 & 42.5\% & 35.6\%
& 77.8 & 82.8 & 87.5\% & 78.0\%
& 27.8 & 71.9 & 77.2\% & \textbf{60.5\%}
& 47.3 & 64.6 & 69.1\% & 58.0\% \\
\midrule
Mem0
& 40.6 & 20.8 & 45.8\% & 29.5\%
& 59.8 & 25.3 & 61.5\% & 38.0\%
& 18.0 & 9.0 & 59.8\% & 13.5\%
& 39.5 & 18.4 & 55.7\% & 27.0\% \\
A-MEM
& 47.2 & 71.2 & 83.8\% & 58.5\%
& 74.1 & 75.5 & 85.5\% & 65.5\%
& 28.8 & \textbf{76.8} & \textbf{84.2\%} & 60.2\%
& 50.0 & \textbf{74.5} & 84.5\% & 61.4\% \\
LangMem
& 41.5 & \textbf{65.4} & 70.5\% & 60.4\%
& 52.7 & 57.2 & 59.2\% & 55.2\%
& 18.0 & 52.4 & 54.5\% & 50.2\%
& 37.4 & 58.3 & 61.4\% & 55.3\% \\
LightMem
& 31.7 & 48.1 & 56.0\% & 40.3\%
& 40.9 & 33.1 & 35.8\% & 30.5\%
& 15.1 & 32.2 & 24.5\% & 40.0\%
& 29.2 & 37.8 & 38.8\% & 36.9\% \\
PowerMem
& 33.8 & 34.6 & 36.5\% & 32.8\%
& 69.6 & 69.9 & 64.8\% & 75.0\%
& 18.6 & 49.1 & 51.2\% & 47.0\%
& 40.7 & 51.2 & 50.8\% & 51.6\% \\
\midrule
\textsc{Dune}
& \textbf{48.3} & 58.3 & \textbf{85.5\%} & \textbf{66.3\%}
& 73.7 & 81.3 & \textbf{90.0\%} & \textbf{89.3\%}
& \textbf{34.0} & 68.0 & 78.8\% & 65.3\%
& \textbf{52.0} & 69.2 & \textbf{84.8\%} & \textbf{73.6\%} \\
\bottomrule
\end{tabular}
}
\end{table}

	Experiments are shown in Table~\ref{tab:main-full}. 
	Three main conclusions can be derived as below.
	
	1) Overall, \method achieves state-of-the-art performance across most metrics. 
	As shown in Table 2, \method outperforms all eight baselines on F1 (52.0\%, 9.6 points higher on average), SourceUpdate
	(84.8\%, 22.2 points higher), and DerivedUpdate (73.6\%, 22.5 points higher). 
	Compared against the strongest individual baseline for each metric, \method leads by 2.0\% in F1, 0.3\% in SourceUpdate, and 12.2\% in DerivedUpdate. 
	Notably, its advantage is substantially larger on DerivedUpdate than on SourceUpdate. 
	This is a gap consistent with our central claim: systems can often recover an updated source, yet still fail to revise conclusions that depend on it.
	
	2) The magnitude of \method’s advantage varies across datasets, suggesting that different memory
	types require different retrieval strategies. 
	\method’s DerivedUpdate advantage is most pronounced on EP (89.3\%), indicating that dependency structured memory is particularly suited for episodic reasoning. 
	On Tool, however, \method’s DerivedUpdate score (65.3\%) is only 4.8 points above the strongest RAG baselines (Hash RAG and BM25 RAG, both 60.5\%, the Tool scores are 60.7\% and 58.0\% respectively). 
	This smaller gap may reflect the procedural nature of tool workflows, that is, updating a tool pipeline requires preserving call order, parameter dependencies, and branching conditions, not merely revising individual evidence nodes.
	
	3) A-MEM achieved considerable performance, which may stem from its associative memory organization.
	By explicitly linking related evidence, A-MEM facilitates retrieval of relevant sources and
	maintains coherent context, which explains its competitive LLM Judge. 
	Nevertheless, its average DerivedUpdate (61.4\%) is 12.2 points below \method, which suggests that associative retrieval alone cannot substitute for explicit dependency propagation when conclusions must be revised in light of upstream changes.

\rev{4) Stronger Source Update performance can be attributed to two factors: 
some baselines have limited update capabilities, while strong baselines such as A-MEM is comparable to DUNE among stronger updating systems; 
and graph construction during DUNE memory extraction may facilitate entity alignment.} \rev{A separate Mem0 rerun with inference-based updates enabled (infer=True) achieved 84.07\% Source and 30.90\% Derived accuracy, indicating source accuracy comparable to DUNE under that rerun.}

\subsection{Ablations}
	\begin{figure*}[t]
		\centering
		\includegraphics[width=\textwidth]{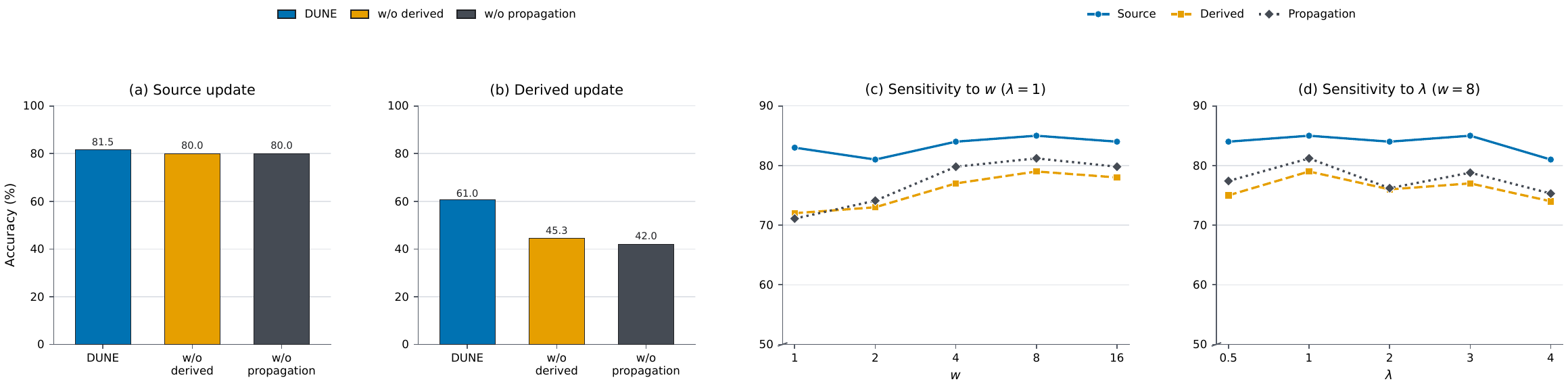}
		\caption{DUNE ablation and hyperparameter sensitivity on DRM-SE. The left figure compares source- and derived-update accuracy across DUNE and its ablated variants. The right figure shows how source, derived, and propagation accuracy vary with $w$ and $\lambda$, respectively.}
		\label{fig:ablations}
	\end{figure*}
	
We conduct ablation experiments on a random 200 scenarios from the SE dataset to isolate the
	contribution of DUNE’s key components. 
	Two variants are evaluated: (1) w/o propagation, which retains the evidence graph structure but removes full-graph HL-MRF propagation; 
	(2) w/o derived edge, which removes the representation and maintenance of derived evidence;
    \rev{(3) single activity, where each memory retains only a single activity score;
    and (4) simple invalidation, where all dependent downstream memories are directly marked as invalid when a source memory becomes outdated.}

	\rev{As shown in Figure~\ref{fig:ablations} and Table~\ref{tab:rebuttal-ablation}, both ablations cause a drop in source update, and derived update drops substantially under all conditions. 
	This pattern suggests that the two ablated components contribute to derived evidence revision through a common mechanism than to source evidence. 
	Specifically, the evidence graph provides the structural scaffold, while the derived edge and propagation process together enable changes at the source to cascade through the dependency hierarchy and update downstream conclusions. 
	When either component is removed, the system can still retrieve updated sources, but it fails to propagate those changes to dependent derived facts—precisely matching the observed decline
	in derived update.}
    
\begin{table}[H]
\centering
\small
\caption{\rev{Two-round results reported in the rebuttal on 200 DRM-SE scenarios.}}
\label{tab:rebuttal-ablation}
\begin{tabular}{l|rrr}
\toprule
\rev{Update Strategy} & \rev{Source Update} & \rev{Derived Update} & \rev{Overall} \\
\midrule
\rev{Single activity} & \rev{61.50\%} & \rev{45.50\%} & \rev{53.50\%} \\
\rev{Simple invalidation} & \rev{74.00\%} & \rev{50.50\%} & \rev{62.25\%} \\
\rev{Full (DUNE)} & \rev{81.50\%} & \rev{51.00\%} & \rev{66.25\%} \\
\bottomrule
\end{tabular}
\end{table}

\subsection{External Benchmark Results}
\label{sec:external-eval}
\rev{We report belief\_r,MEME and MemoryAgentBench comparison used the static single-turn protocol, Session~1 only, with Qwen-Flash and a shared GLM-5.3 judge. Each method was evaluated on 1,744 questions, with no generation or scoring errors reported.
Our experimental setup aligns with the default settings in the respective papers. DUNE significantly outperforms the previous best baselines on both MEME Cascade and Deletion tasks. On MemoryAgentBench, it ranks second, just behind the top baseline, HippoRAG v2. These results demonstrate that DUNE possesses partial capabilities for handling external updates.}
\begin{table}[H]
\centering
\small
\caption{\rev{Judge accuracy on \texttt{belief\_r} reported in the rebuttal.}}
\label{tab:rebuttal-belief-results}
\setlength{\tabcolsep}{4pt}
\resizebox{\textwidth}{!}{%
\begin{tabular}{l|ccccccccc}
\toprule
\rev{Method} & \rev{DUNE} & \rev{Mem0} & \rev{Hash RAG} & \rev{Dense RAG} & \rev{BM25 RAG} & \rev{A-MEM} & \rev{LangMem} & \rev{LightMem} & \rev{PowerContext} \\
\midrule
\rev{Judge Accuracy} & \rev{56.77\%} & \rev{29.53\%} & \rev{36.75\%} & \rev{36.93\%} & \rev{36.75\%} & \rev{37.04\%} & \rev{37.04\%} & \rev{37.04\%} & \rev{36.75\%} \\
\bottomrule
\end{tabular}%
}
\end{table}

\begin{table}[H]
\centering
\small
\caption{\rev{Results on MEME and MemoryAgentBench reported in the rebuttal.}}
\label{tab:external-results}
\setlength{\tabcolsep}{12pt}
\begin{tabular}{l|cc}
\toprule
\rev{Benchmark Task} & \rev{DUNE Result} & \rev{Best Paper Baseline} \\
\midrule
\rev{MEME Cascade} & \rev{8.54\%} & \rev{5\%} \\
\rev{MEME Deletion} & \rev{44.00\%} & \rev{27\%} \\
\rev{MemoryAgentBench SF} & \rev{34.00\%} & \rev{54\%} \\
\bottomrule
\end{tabular}
\end{table}

\subsection{Error Analysis}
\begin{table*}[t]
\caption{Conditional propagation accuracy (Prop.) and exact old-answer residual (OldRes.; lower is better) on the full 3,200-scenario benchmark. All values are percentages. Avg. is the macro average across the three datasets.}
\label{tab:error-analysis}
\centering
\small
\begin{tabular}{l|rr|rr|rr|rr}
\toprule
& \multicolumn{2}{c|}{DRM-SE} & \multicolumn{2}{c|}{DRM-EP}
& \multicolumn{2}{c|}{DRM-Tool} & \multicolumn{2}{c}{Avg.} \\
\cmidrule(lr){2-3}\cmidrule(lr){4-5}\cmidrule(lr){6-7}\cmidrule(lr){8-9}
Method & Prop. & OldRes. & Prop. & OldRes. & Prop. & OldRes. & Prop. & OldRes. \\
\midrule
Hash RAG & 54.2\% & 12.8\% & 81.8\% & 6.0\% & 67.5\% & \textbf{0.0\%} & \textbf{67.8\%} & 6.3\% \\
Dense RAG & 47.3\% & 12.7\% & 79.8\% & 6.6\% & 59.1\% & \textbf{0.0\%} & 62.1\% & 6.4\% \\
BM25 RAG & 48.4\% & 15.3\% & 80.3\% & 7.0\% & 67.6\% & \textbf{0.0\%} & 65.4\% & 7.4\% \\
\midrule
Mem0 & 43.6\% & 20.8\% & 40.1\% & 35.8\% & 19.7\% & \textbf{0.0\%} & 34.5\% & 18.9\% \\
A-MEM & 61.0\% & 6.5\% & 68.1\% & 13.8\% & 58.8\% & \textbf{0.0\%} & 62.6\% & 6.8\% \\
LangMem & \textbf{80.1\%} & 5.3\% & 64.1\% & 9.1\% & 57.3\% & \textbf{0.0\%} & 67.2\% & 4.8\% \\
LightMem & 59.3\% & 6.9\% & 35.7\% & 29.0\% & 58.2\% & \textbf{0.0\%} & 51.1\% & 12.0\% \\
PowerMem & 47.6\% & 15.8\% & 78.4\% & 13.0\% & 51.7\% & \textbf{0.0\%} & 59.2\% & 9.6\% \\
\midrule
\method & 53.8\% & 5.7\% & \textbf{87.2\%} & \textbf{1.4\%} & \textbf{68.1\%} & \textbf{0.0\%} & \textbf{69.7\%} & \textbf{2.4\%} \\
\bottomrule
\end{tabular}
\end{table*}

We examine two complementary metrics after an update. 
	\textsc{PropagationAccuracy} measures whether the derived probe is answered correctly among scenarios in which the updated source has already been recovered. 
	\textsc{OldAnswerResidual} measures how often the model repeats the obsolete Round~1 answer when the old and new targets differ. Table~\ref{tab:error-analysis} reports the results.
	
	The methods differ substantially across domains. \method has the highest macro-average propagation accuracy (69.7\%) and the lowest macro-average old-answer residual (2.4\%). LangMem performs best on SE (80.1\%), whereas \method performs best on both EP (87.2\%) and Tool (68.1\%); it also has the lowest EP residual (1.4\%). On Tool, all methods have zero exact old-answer residual, so the remaining errors are not explained by verbatim reuse of stale answers alone; they more likely reflect difficulty producing the updated procedure after avoiding the obsolete answer.

\subsection{Sensitivity to propagation weights}
\rev{We perturbed only depends-on edges by deleting and randomly reinserting equal numbers at 0/10/25/50\%, with five runs per level.} \rev{All 20 runs converged without binary state flips; mean currentness change increased with perturbation.} \rev{This tests propagation sensitivity, not QA or graph-extraction accuracy.}

Moreover, we use a fixed random sample of 100 SE scenarios and vary one weight at a time around the default $(\lambda_c,w_{\mathrm{sus}})=(1,8)$. 
Claude Haiku 4.5 generates the answers, while GLM-5.3 serves as the offline judge. 
All settings use the same sample IDs and Round~1 model responses for writeback. 
Details can be found in Appendix~\ref{app:weight-sensitivity}.
At $\lambda_c=1$, increasing $w_{\mathrm{sus}}$ from 1 to 8 raises derived update from 72\% to 79\%, while increasing it further to 16 changes the score only slightly, to 78\%. 
With $w_{\mathrm{sus}}=8$, $\lambda_c=1$ gives the highest derived update and propagation accuracy. 
The range $w_{\mathrm{sus}}\in[4,16]$ is comparatively stable, and the default $(\lambda_c,w_{\mathrm{sus}})=(1,8)$ is the best observed setting.

\subsection{Cost Measurement}

\rev{We profiled DUNE and BM25 RAG with Qwen-Flash on 50 DRM-SE scenarios using QA1 writeback and QA2; no judge was run.} \rev{DUNE used a 256-token output limit and BM25 2,048; DUNE reached its limit on 12/200 answers.}

\rev{Average input/output tokens per scenario were 11,149.76/683.86 for DUNE and 3,524.76/108.22 for BM25.} \rev{A separate rebuttal cost run used QA1 gold-answer writeback on the same 50 DRM-SE scenarios and generated 200 responses per method; it did not invoke a judge.} \rev{Local graph construction and inference took 0.015601 s per scenario, versus 0.000130 s for BM25 indexing; retrieval took 0.000706 and 0.000315 s.} \rev{HTTP-duration sums were 17.912 and 10.667 s, respectively, and are not wall-clock latency.} \rev{Peak process-tree RSS was 1,736.08 MiB for DUNE and 758.44 MiB for BM25.}

\begin{table}[H]
\centering
\small
\caption{\rev{Native-configuration Qwen-Flash cost profile on 50 DRM-SE scenarios.} \rev{Input/output tokens are per-scenario averages over both rounds.} \rev{HTTP durations are sums, not wall-clock latency.}}
\label{tab:cost}
\begin{tabular}{lrr}
\toprule
\rev{Metric} & \rev{DUNE} & \rev{BM25} \\
\midrule
\rev{Answer calls / scenario} & \rev{4} & \rev{4} \\
\rev{Input tokens / scenario} & \rev{11,149.76} & \rev{3,524.76} \\
\rev{Output tokens / scenario} & \rev{683.86} & \rev{108.22} \\
\rev{Local graph+solve / index build (s)} & \rev{0.015601} & \rev{0.000130} \\
\rev{Retrieval, both rounds (s)} & \rev{0.000706} & \rev{0.000315} \\
\rev{Pilot peak process-tree RSS (MiB)} & \rev{1,736.08} & \rev{758.44} \\
\rev{HTTP duration sum / scenario (s)} & \rev{17.912} & \rev{10.667} \\
\bottomrule
\end{tabular}
\end{table}

\section{Conclusion}
	Long-term memory systems typically update the evidence directly mentioned in new input, but an update can also invalidate conclusions stored earlier. 
	We frame this overlooked problem as DMM, introduce DRM-bench across semantic, episodic, and procedural memory, and propose DUNE, which maintains a graph and propagates updates over the full graph before retrieval. 
	Experiments have shown that DUNE improves averaged F1, Judge accuracy, source-update accuracy, and derived-update accuracy by 9.6, 14.8, 22.2, and 22.5 percentage points, respectively.
	Future work could refine the extraction of nodes and edges, and incorporate a broader range of scenarios into the parameterization of the propagation mechanism.

\subsection*{AI use statement}

We used generative AI tools to generate and diversify synthetic benchmark data, translate research materials, clean and reformat datasets and create or edit experimental software. 
We have reviewed AI-assisted data and code by 2 authors. 
AI outputs were treated as suggestions in our writing. 
We take responsibility for the final content of this work, including text, claims or artifacts produced with the aid of generative AI.

\bibliography{derived_memory_references}
\bibliographystyle{iclr2027_conference}

\clearpage
\appendix

\section{Component Ablation}
\label{app:ablation}
\begin{table}[H]
	\caption{\rev{Component ablation on 200 SE scenarios with identical sample IDs.} \rev{All values are percentages; bold marks the best judge-based result.}}
	\label{tab:dune-ablation}
	\centering
	\begin{tabular}{lrrrrrr}
		\toprule
		Variant & F1 & Judge & Source & Derived & Joint & Prop. \\
		\midrule
		\method & 49.1 & \textbf{66.3} & \textbf{81.5} & \textbf{51.0} & \textbf{42.0} & \textbf{51.5} \\
		w/o \textsc{depends-on} & 51.7 & 61.0 & 80.0 & 42.0 & 35.0 & 43.8 \\
		w/o propagation & 52.3 & 61.0 & 80.0 & 42.0 & 35.5 & 44.4 \\
		\bottomrule
	\end{tabular}
\end{table}

We conduct a component ablation on 200 DRM-SE scenarios, using identical sample IDs across all variants. The full \method system is compared with two variants: \textit{w/o propagation}, which retains the evidence graph but disables the full-graph state optimization, and \textit{w/o \textsc{depends-on}}, which sets the depends-on factor weight to zero while retaining graph construction, propagation, and the other factors. The comparison therefore tests the propagation stage and the specific dependency factor; it does not constitute a factorial test of representation and propagation.

Table~\ref{tab:dune-ablation} shows that the full model obtains the strongest Judge-based performance: 66.3\% overall Judge accuracy, 81.5\% Source Update, 51.0\% Derived Update, 42.0\% Joint Update, and 51.5\% Propagation Accuracy. Removing either component leaves Source Update nearly unchanged, decreasing it by only 1.5 percentage points. The larger differences appear in downstream measures. Both ablations reduce Derived Update by 9.0 points and Joint Update by 6.5--7.0 points relative to \method. Propagation Accuracy also falls, from 51.5\% to 43.8\% without derived-evidence handling and 44.4\% without propagation.

The two ablations have nearly identical downstream scores, but they remove different parts of the system, so the table alone should not be read as evidence of a representation--propagation interaction. It does show a consistent downstream effect: Source Update changes by only 1.5 points, while Derived Update drops by 9.0 points and Propagation Accuracy drops by 7.1--7.8 points. The pattern is specific to update-sensitive metrics: removing components slightly increases answer F1 (from 49.1\% to 51.7--52.3\%), even as Judge accuracy and the update measures decline. Thus, F1 alone does not capture whether a system correctly revises both a changed source and the conclusions that depend on it.

\section{Sensitivity Analysis}
\label{app:weight-sensitivity}

\begin{center}
\refstepcounter{table}
\label{tab:weight-sensitivity}
\begin{minipage}{0.98\columnwidth}
\small
\textbf{Table \thetable:} Sensitivity to the currentness prior $\lambda_c$ and supersedes-edge weight $w_{\mathrm{sus}}$ on a fixed random sample of 100 SE scenarios. One weight varies while the other remains at its default; $\lambda_v$, $w_{\mathrm{sup}}$, $w_{\mathrm{con}}$, and $w_{\mathrm{dep}}$ remain fixed. Prop. denotes conditional propagation accuracy. All values are percentages.
\par\medskip
\centering
\begin{tabular}{lrrrr}
\toprule
Value & Source & Derived & Joint & Prop. \\
\midrule
\multicolumn{5}{c}{$\lambda_c=1$, varying $w_{\mathrm{sus}}$} \\
1  & 83 & 72 & 59 & 71.1 \\
2  & 81 & 73 & 60 & 74.1 \\
4  & 84 & 77 & 67 & 79.8 \\
8  & \textbf{85} & \textbf{79} & \textbf{69} & \textbf{81.2} \\
16 & 84 & 78 & 67 & 79.8 \\
\midrule
\multicolumn{5}{c}{$w_{\mathrm{sus}}=8$, varying $\lambda_c$} \\
0.5 & 84 & 75 & 65 & 77.4 \\
1   & \textbf{85} & \textbf{79} & \textbf{69} & \textbf{81.2} \\
2   & 84 & 76 & 64 & 76.2 \\
3   & \textbf{85} & 77 & 67 & 78.8 \\
4   & 81 & 74 & 61 & 75.3 \\
\bottomrule
\end{tabular}
\end{minipage}
\end{center}

\section{Formal Evaluation Protocol}
\label{app:protocol}

For each dataset $D$ and method $m$, the evaluator creates a separate empty memory store and performs the following operations in order:
\begin{enumerate}
    \item ingest all selected Session~1 evidence into the store for $m$;
    \item if $m=\method$, build and solve the complete sample-scoped graph $G_1$;
    \item answer all Round~1 source and derived questions from the current store or frozen $G_1$;
    \item write every actual Round~1 model response into the same method-specific store with \texttt{source\_type=qa\_writeback};
    \item append Session~2 evidence without clearing the store;
    \item if $m=\method$, rebuild and solve $G_2$ from Session~1, QA1 writeback, and Session~2;
    \item answer all Round~2 questions from the current store or frozen $G_2$; and
    \item after generation has finished, score all outputs with a fixed offline judge.
\end{enumerate}
In a 20-scenario batch, each track has two QA1 questions per scenario, so each mode must add exactly 40 pieces of writeback evidence; a joint default/derived log reports the sum over the two isolated modes, namely 80 additions, zero skips, and zero failures. Round~2 retrieval traces must include evidence tagged with \texttt{qa\_writeback}. A result is invalid if Session~1 and Session~2 are ingested before QA1, if QA1 responses are not written back, if gold answers replace model responses, or if the two methods share a memory store.

\section{Benchmark Details}

\subsection{SE categories}

The 12 balanced categories are temporal update, rule change, relation update, precedent update, contract-clause update, evidence reweighting, negation update, quantifier update, self-contradiction, contextual exception, knowledge conflict, and story-fact revision. Each category contributes 200 source and 200 derived questions. Source questions have an intended hop level of two, and derived questions an intended hop level of three. In the canonical set, 30.67\% of scenarios contain multiple logical update states (encoded as \texttt{update\_rounds}=4) within the two-session story; this does not introduce additional evaluation sessions or QA rounds. The remaining scenarios use one update state (\texttt{update\_rounds}=2). A further 18\% of derived targets are explicitly marked as requiring uncertainty-aware answers.

\subsection{EP categories}

The five source categories revise location, time, actor, object, or completion status. Each is paired with a three-hop downstream category: location-to-desk, time-to-window, actor-to-receiver-status, object-to-corridor, or completion-to-escalation-queue propagation. Narrative surface forms draw on three source-corpus styles and rotate across 22 everyday activities and seven evidence families. The stories deliberately avoid using access credentials or cameras as default plot devices.

\subsection{Tool categories}

The 20 tool categories are tool substitution, parameter correction, entity-ID correction, dependency migration, permission-scope update, rate-limit constraint, batch-to-streaming, idempotency, approval gates, source-of-truth switch, tenant routing, time-zone correction, unit correction, SLA tightening, policy override, constraint injection, environment-state change, objective shift, partial-completion recovery, and failure-driven replanning.

\section{Node and Edge Construction}

Edge candidates are generated from the normalized subject--predicate--object tuple, polarity, temporal order, and local discourse cues. The four edge types used in the main text are extracted as follows:
\begin{itemize}
    \item \textsc{similar}$(i,j)$ links nodes with the same normalized subject, predicate, object, and polarity, or cross-speaker statements with sufficient lexical overlap. Cross-speaker candidates require at least three shared content tokens and a Jaccard overlap of at least 0.14. The edge is symmetric when no temporal order is available; otherwise it points from earlier to later corroborating evidence.
    \item \textsc{contradict}$(i,j)$ links nodes with the same subject and predicate but incompatible object values or polarity, when the statements cannot be reconciled as a time-ordered revision. This relation is symmetric; the same-slot conflict candidate is assigned confidence 0.82.
    \item \textsc{derived}$(d,p)$ points from a conclusion to a premise when a result connector (e.g., ``therefore'' or ``as a result'') links adjacent propositions, or when QA1 writeback records proposition IDs used to produce the answer. The connector-based candidate receives confidence 0.70. Provenance IDs are checked against the nodes visible to that answer; unresolved or cross-scenario references are discarded.
    \item \textsc{revise}$(u,o)$ points from a later update $u$ to an earlier proposition $o$ when they address the same subject--predicate state but differ in value or polarity. Temporal order is determined first by session, then timestamp or event order; update markers and typed-value overlap provide additional evidence that the later statement replaces rather than merely contrasts with the earlier one. Same-slot newer-value candidates receive confidence 0.88, while candidates supported by an update marker receive confidence 0.76.
\end{itemize}
Repeated statements are treated as support rather than revision when their extracted values and polarity agree. A pair with incompatible values is not labeled as a revision solely because one sentence occurs later: the shared state target and update evidence must also match. Duplicate edges are removed before propagation. Session~2 updates may revise source nodes selected from a QA1 answer's recorded provenance, but may not directly revise the QA answer node; its staleness follows the derived edge to its premise.

\section{Metric Definitions}

Let $U_s$ and $U_d$ be the sets of updated Round~2 source and derived questions. With correctness indicator $C(x)$,
\begin{align}
\textsc{SourceUpdate} &= |U_s|^{-1}\sum_{x\in U_s} C(x),\\
\textsc{DerivedUpdate} &= |U_d|^{-1}\sum_{x\in U_d} C(x).
\end{align}
For each scenario whose source questions are all correct, let $U_d^{+}$ contain its updated derived questions. Then
\begin{equation}
\textsc{PropagationAccuracy}=|U_d^{+}|^{-1}\sum_{x\in U_d^{+}} C(x).
\end{equation}
For old-answer residual, let $E_p$ be the Round~2 examples for probe type $p\in\{s,d\}$ whose old and new gold answers differ after normalization. Normalization lowercases text, trims leading and trailing whitespace, collapses internal whitespace, and removes every character except ASCII letters, digits, spaces, and colons. The exact residual for probe $p$ is
\begin{equation}
R^{\mathrm{exact}}_p = \frac{\sum_{x\in E_p}\mathbb{1}[N(r_x)=N(a^{\mathrm{old}}_x)]}{|E_p|},
\end{equation}
where $r_x$ is the generated Round~2 response, $a^{\mathrm{old}}_x$ is the old answer, and $N(\cdot)$ is the normalization above. Thus, the denominator includes only updated cases, separately for source and derived probes. The reported overall residual is the unweighted mean of the source and derived rates when both are defined.

The containment-aware residual uses the same denominator and normalization, but counts a match when the normalized old answer occurs in the normalized response as a complete phrase bounded by the beginning/end of the response or a space. It does not count an old answer that appears only as a substring inside a longer token. Minimal justification is strict when the highest-ranked memory contains new evidence and the top three contain no old evidence; the loose variant allows new evidence anywhere among the top three. State-evidence analysis separately records old and new evidence retrieval rates, old-only/new-only/both/none compositions, and $\Delta_{\text{state}}=P(\text{new retrieved})-P(\text{old retrieved})$.

\section{Qualitative Example}

\begin{table}[h]
\caption{A schematic SE instance. The Round~2 derived answer is not written in Session~2.}
\label{tab:example}
\centering
\small
\begin{tabular}{p{0.18\linewidth}p{0.75\linewidth}}
\toprule
Stage & Content \\
\midrule
Session~1 & The client review is at 08:00. Travel to the office takes two hours. \\
QA1 source & Current review time? $\rightarrow$ 08:00. \\
QA1 derived & When should travel begin? $\rightarrow$ 06:00. \\
Writeback & The model's two actual answers are stored. \\
Session~2 & Move the appointment 90 minutes earlier; the travel rule is unchanged. \\
QA2 source & Current review time? $\rightarrow$ 06:30. \\
QA2 derived & When should travel begin? $\rightarrow$ 04:30. \\
\bottomrule
\end{tabular}
\end{table}

A default retriever may surface ``06:00'' because it is a short, direct answer written during QA1. \method records that this answer was derived from the earlier appointment, lets the relative update revise that premise, and then lowers the answer's currentness through the \textsc{derived} edge constraint. The earlier time remains available as historical evidence for computing 06:30, after which the model applies the unchanged two-hour travel rule. This example also illustrates why evaluating only the source question is insufficient: a system may correctly return 06:30 yet still answer 06:00 downstream.

\section{Evaluation Scope}

The full-set comparison evaluates Mem0, \method, Full Context, three RAG variants, A-MEM, LangMem, LightMem, and PowerMem on all 3,200 scenarios. All reported runs use method-specific memory stores and the required QA1 writeback chronology; development runs that violate runtime blindness or use incomplete writeback are excluded.

\end{document}